\documentclass[10pt,twocolumn,letterpaper]{article}
\PassOptionsToPackage{table}{xcolor}
\usepackage[pagenumbers]{cvpr}

\usepackage{amsmath,amsfonts,bm}

\def\Figref#1{Figure~\ref{#1}}

\def\Secref#1{Section~\ref{#1}}

\def\eqref#1{equation~\ref{#1}}
\def\Eqref#1{Equation~\ref{#1}}

\def\1{\bm{1}}

\DeclareMathAlphabet{\mathsfit}{\encodingdefault}{\sfdefault}{m}{sl}
\SetMathAlphabet{\mathsfit}{bold}{\encodingdefault}{\sfdefault}{bx}{n}

\def\gS{{\mathcal{S}}}

\usepackage{xspace}
\usepackage[nolist,nohyperlinks]{acronym}

\xspaceaddexceptions{\%}

\newcommand{\system}{\textup{PhysHow}\xspace}
\newcommand{\dataset}{\textup{PhysHow-Studio}\xspace}

\def\Tabref#1{Table~\ref{#1}}

\newcommand{\inlinelogo}[1]{\raisebox{-0.12em}{\includegraphics[height=0.85em,width=1.1em,keepaspectratio]{figures/logo/#1.pdf}}\,}
\newcommand{\modellogo}[1]{\makebox[1.3em][l]{\raisebox{-0.14em}{\includegraphics[height=0.85em,width=1.08em,keepaspectratio]{figures/logo/#1.pdf}}}}
\newcommand{\collogo}[1]{\raisebox{-0.12em}{\includegraphics[height=0.8em,width=1.0em,keepaspectratio]{figures/logo/#1.pdf}}\,}

\acrodef{llm}[LLM]{large language model}
\acrodef{vlm}[VLM]{vision-language model}
\acrodef{vla}[VLA]{vision-language-action}
\acrodef{ik}[IK]{inverse kinematics}
\acrodef{dof}[DoF]{degree of freedom}
\acrodefplural{dof}[DoF]{degrees of freedom}
\acrodef{sr}[SR]{success rate}

\usepackage{url}
\usepackage{graphicx}
\usepackage{booktabs}
\usepackage{tabularx}
\usepackage{array}
\usepackage{multirow}
\usepackage{microtype}
\usepackage{amsmath}
\usepackage{algorithm}
\usepackage{algpseudocode}
\usepackage[most]{tcolorbox}
\newtcolorbox{promptbox}[1]{enhanced, breakable, colback=gray!4, colframe=gray!55, boxrule=0.5pt, arc=2pt, left=5pt, right=5pt, top=4pt, bottom=4pt, fonttitle=\small\bfseries, coltitle=black, colbacktitle=gray!15, title={#1}, fontupper=\small}

\definecolor{cvprblue}{rgb}{0.21,0.49,0.74}
\usepackage[breaklinks,colorlinks,allcolors=cvprblue]{hyperref}

\title{PhysHow: Grounding Procedural Knowledge into Physical Experience}

\definecolor{stanfordred}{HTML}{8C1515}
\author{%
  Jieneng Chen\textsuperscript{1,*}\quad
  Ruihong Shen\textsuperscript{2,*}\quad
  Chengxin Qian\textsuperscript{2,*}\quad
  Evans Han\textsuperscript{1}\quad
  Haowen Zhou\textsuperscript{1}\\
  Sean Wu\textsuperscript{1}\quad
  Joshua B. Tenenbaum\textsuperscript{3}\quad
  Zhanpeng He\textsuperscript{1}\quad
  James Zou\textsuperscript{1}\quad
  Jiajun Wu\textsuperscript{1}\\[0.5em]
  {\normalsize
    \textsuperscript{1}Stanford University\quad
    \textsuperscript{2}Johns Hopkins University\quad
    \textsuperscript{3}Massachusetts Institute of Technology}\\[0.3em]
  \href{https://physhow.github.io}{\large\textcolor{stanfordred}{\texttt{physhow.github.io}}}%
}

\definecolor{phFrame}{HTML}{B9C3CC}
\definecolor{phBg}{HTML}{FAF4EA}
\definecolor{phInk}{HTML}{2F3B45}
\definecolor{phGrey}{HTML}{56838A}

\begin{document}

\AddToHookNext{shipout/foreground}{%
  {%
    \put(\LenToUnit{\oddsidemargin+1in},\LenToUnit{-0.78in}){\includegraphics[height=0.24in]{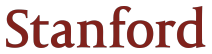}}%
    \put(\LenToUnit{\oddsidemargin+1in+\textwidth},\LenToUnit{-0.773in}){\makebox[0pt][r]{\includegraphics[height=0.23in]{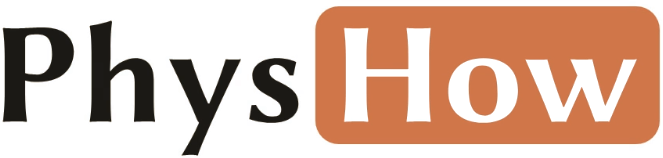}}}%
    \put(\LenToUnit{\oddsidemargin+1in},\LenToUnit{-0.88in}){\rule{\textwidth}{0.6pt}}%
  }}

\twocolumn[{%
\renewcommand\twocolumn[1][]{#1}%
\maketitle
\begin{center}
  \centering
  \includegraphics[width=\linewidth]{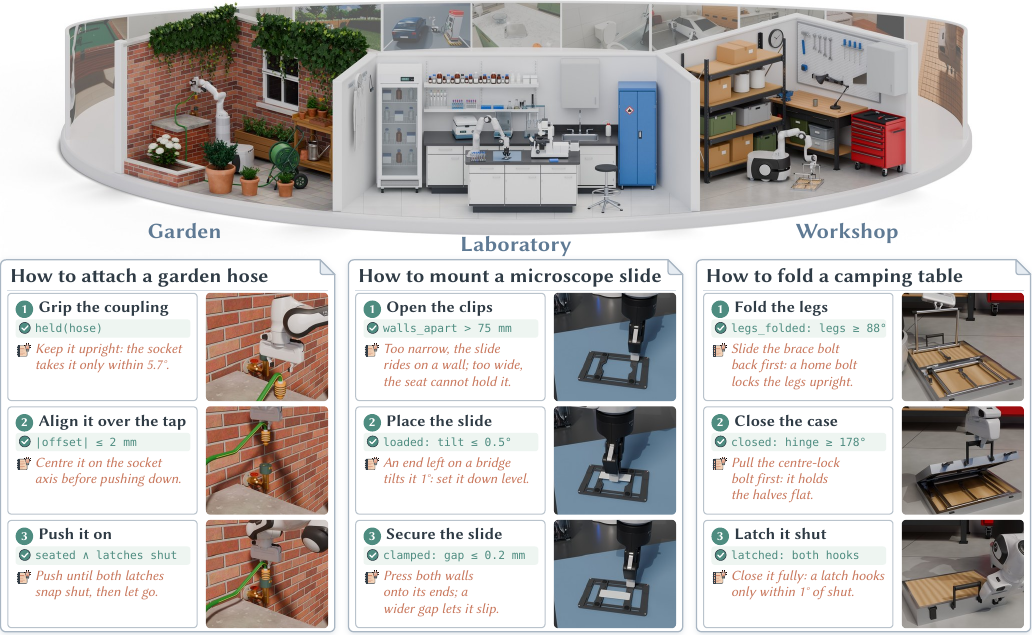}
  \captionof{figure}{\textbf{Grounding written procedures into verifiable physical experience.} Everyday how-to guides specify high-level step order---such as mounting a microscope slide, folding a camping table, or attaching a garden hose---while omitting the physical preconditions and contact mechanics behind each step. \system compiles written guides into simulation environments with executable mechanisms and outcome checks, enabling robot policies to practice and acquire the requirements that texts leave unstated.}
  \label{fig:teaser}
\end{center}%
\vspace{1em}
}]
{\let\thefootnote\relax\footnotetext{$^*$Equal contribution.}}

\begin{abstract}

Coding agents improve quickly because every software task can be checked by running its tests.
Physical procedures, however, have no such check.
Over 200{,}000 online guides tell a person to ``rinse the test tube,'' but not that water enters only beneath the running spout or that a filled tube spills when tilted, details a robot can learn only by trying.
We present \system, which grounds written procedures into simulation environments where such details become physical experience.
From a guide, a coding agent writes the scene, subgoals with safety constraints, and physical interaction rules, and revises them from simulation diagnostics until the environment passes a physical fail-to-pass check.
The goal must stay unmet when the robot stays still, and a closed-loop expert must reach it in every sampled scene, so environments are verified without human inspection.
\system achieves over 90\% physical validity and produces \dataset, a collection of 500 environments.
Frontier agentic policies achieve at most 28.9\% success on the evaluation set, revealing their limited ability to handle the diverse physical tasks.
Practice in \dataset raises average success across two models on unseen tasks from 25.0\% to 37.5\%, while expert demonstrations improve a $\pi_{0.5}$ policy from 0\% to 14.5\% without human teleoperation.
Surprisingly, \system-derived experience also improves real-world robot execution without live human guidance: on tube insertion, two agentic models each succeed in all five trials, compared with three of five for a human-guided baseline, while more than halving mean trial duration.
\system paves a way for robots to turn written procedures into physical experience at scale.
\end{abstract}

\section{Introduction}
\label{sec:intro}
\acresetall

Code repositories and operating systems provide ready-made execution environments for agents.
Within these environments, real-world software engineering and computer-related problems can be turned into executable, checkable tasks~\cite{yang2024sweagentic,jimenez2024swebench,xie2024osworld}.
For software engineering tasks, fail-to-pass checks validate candidates by requiring the relevant tests to fail initially and pass after a reference solution is applied.
Automating these checks allows candidate tasks to be validated and assembled into large collections.
Drawing on the abundant existing coding materials in our digital world, these collections provide scalable training environments with verifiable feedback, and continue to push the performance frontier of coding agents.

For physical procedures, however, these ingredients do not come ready-made.
Procedural knowledge for a vast range of everyday tasks is widely available in sources such as maintenance manuals, laboratory protocols, and over 200{,}000 online how-to guides~\citep{koupaee2018wikihow}.
These resources could help robots learn to perform a wide range of everyday physical tasks.
However, most of the textual procedural knowledge only describes what to do, rarely specifying the physical interaction behind each step.
For example, ``rinse the test tube by filling it with water'' leaves unspecified how the faucet valve operates, when water enters the tube, or how it spills during tilting.
This challenges an environment builder to implement these mechanisms, define what counts as completion, and provide a robot policy demonstrating the task can be done.
Additionally, the coverage of existing simulation suites and task generators~\citep{wang2024robogen,hua2024gensim2,chen2026robotwin2} depends on the assets and interaction mechanisms they support. 
Extending this coverage to new procedures often requires authoring additional assets and task checks, making it difficult to scale.

We therefore present \system, an agentic system that turns written procedures into executable environments for robot practice with automated acceptance checks.
For each procedure, a coding agent \textbf{(a)} defines the scene configuration, \textbf{(b)} decomposes the procedure with subgoal predicates, \textbf{(c)} specifies safety constraints, and \textbf{(d)} implements state-dependent physical transitions.
For example, in a test-tube rinsing task, the agent places a faucet, a sink, and a tube in the scene and varies their poses across sampled configurations.
It specifies when each rinsing step is complete and which conditions the robot must respect during execution.
State-dependent interactions are implemented correspondingly so that water enters the tube only when the valve is open and the tube opening is beneath the spout, and spills when the filled tube tilts.
Finally, a robot can then attempt the procedure and observe these consequences, gaining physical experience that the guide leaves unspecified.
A meaningful task must require robot action and be feasible to complete.
\system therefore accepts an environment only if a no-action baseline fails to complete the task and a closed-loop expert policy completes it in every sampled scene.
When either check fails, \system returns structured diagnostics that guide the agent in revising the environment or expert policy, after which both checks are repeated.
This automated validation and revision loop enables environments to be constructed and validated at scale from written guides without per-environment human inspection.

Across written guides and existing task suites, \system achieves over \(90\%\) physical validity and multi-scene solvability, outperforming vanilla coding harnesses and GenSim2. 
Using \system, we build \dataset with \(500\) environments. On a \(30\)-task evaluation subset, frontier agentic policies achieve only \(12.2\%\)–\(28.9\%\) full-task success, while zero-shot \(\pi_{0.5}\) completes none of the tasks. 
Practice in these environments raises average success across two agentic policies from \(25.0\%\) to \(37.5\%\) on \(12\) unseen tasks. 
On a real Franka robot, both experience-equipped policies achieve \(100\%\) tube-insertion success, compared with \(60\%\) for human-guided 6-Astra and \(0\%\) for zero-shot 6-Astra. 
Both policies also achieve \(100\%\) slide-grasping success, although full slide mounting remains challenging at \(20\%\) success each. 

Our main contributions are:
\begin{itemize}
  \item \textbf{\system}, an agentic system that compiles written guides into simulation environments with physics-triggered transition rules, scene distributions, and a physical fail-to-pass check certified by a closed-loop expert.
  \item \textbf{\dataset}, a suite of 500 verified procedural environments with closed-loop experts for policy evaluation, trial-and-error practice, and demonstration generation.
 \item \textbf{Transferable physical experience.} We show that practice in generated environments improves execution on unseen tasks and a real robot, outperforming live human guidance on tube insertion, while certified expert demonstrations support VLA training without human teleoperation.
\end{itemize}

\section{Related Work}
\label{sec:related}

\begin{figure*}[t]
  \centering
  \includegraphics[width=\linewidth]{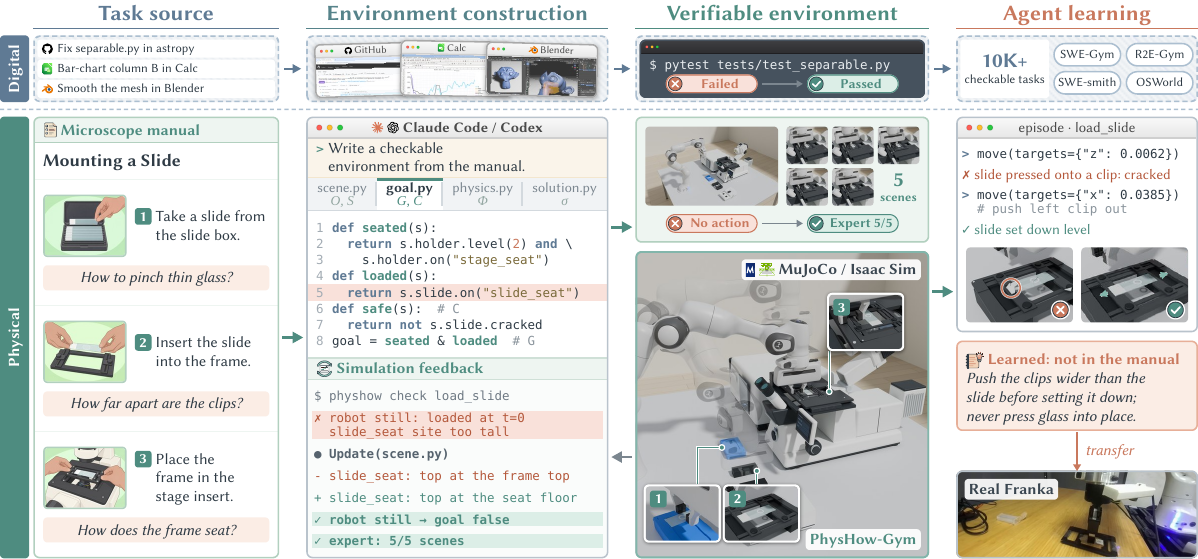}
  \caption{\textbf{Overview of \system.} Just as fail-to-pass unit tests verify digital agent tasks at scale (\emph{top}), \system brings automatic verification to physical manipulation (\emph{bottom}). From a written guide, a coding agent authors the objects and scene distribution ($O, \gS$), goal predicates and safety constraints ($G, C$), transition rules ($\Phi$), and closed-loop expert ($\sigma$), revising them via simulation diagnostics until the goal stays false under no action and $\sigma$ succeeds across five scenes---yielding checkable environments where policies practice and transfer learned precautions to real robots.}
  \label{fig:pipeline}
\end{figure*}

\paragraph{Procedural knowledge and embodied planning.}
Procedural knowledge has been studied through instructional videos~\citep{miech2019howto100m,zhukov2019crosstask}, web how-to guides~\citep{koupaee2018wikihow}, and knowledge graphs for embodied planning~\citep{puig2018virtualhome,huang2022language,zhou2025hpkg}. These works align procedures with video or plan action sequences, without modeling the contact physics of each step. BEHAVIOR-1K~\citep{li2022behavior1k} defines 1,000 everyday activities with predicate-based goals, but its activity definitions and transition rules are written by hand, so adding activities requires further manual authoring. \system constructs such environments automatically from written guides, including the objects, mechanisms, and outcomes that a guide does not specify.

\vspace{-0.6em}
\paragraph{Generated assets, tasks, and environments.}
\looseness=-1
Recent work generates simulation assets and scenes from programs or language~\citep{zhou2026articraft,cai2026artisan,yang2024holodeck,xiong2026text2sim}. Code also serves as an explicit world representation recovered from video, whether as spatial code for reasoning~\citep{chen2026spatialcode} or as executable graphics programs that reproduce scene dynamics~\citep{shen20264dcodebench}. Robot task generators propose tasks and solve them with planning or learning~\citep{wang2024gensim,wang2024robogen,hua2024gensim2,gong2025anytask}, audit and repair task feasibility~\citep{wei2026fate}, or compile language instructions into task specifications~\citep{wang2026roboplayground}. These generators build on existing assets and native simulator physics. \system derives task-specific assets and interaction mechanisms from each guide and accepts an environment only after a closed-loop expert solves every sampled scene.

\vspace{-0.6em}
\paragraph{Scalable robot data.}
\looseness=-1
Another line of work scales robot data for fixed tasks by adapting human demonstrations to new scenes~\citep{mandlekar2023mimicgen}, generating execution code under domain randomization~\citep{chen2026robotwin2}, expanding verified coding-agent solutions into trajectories~\citep{shen2026embodiedswe}, or reconstructing simulation environments from real videos~\citep{ranawaka2026simfoundry,ren2026real2gym}. Because each \system environment includes a certified closed-loop expert, data grows with both the number of tasks and the number of rollouts per task. Prior work fixes a narrow task distribution, scales data within fixed tasks, or composes tasks from existing assets and simulator physics, whereas \system generates new tasks from everyday written procedures with their assets, mechanisms, and certified experts.

\vspace{-0.6em}
\paragraph{Checkable environments for digital agents.}
\looseness=-1
Benchmarks for frontier coding agents (\eg, GPT, Claude, and Gemini) span software engineering~\citep{jimenez2024swebench}, computer use~\citep{xie2024osworld}, and knowledge work~\citep{shepard2026automationbench}. They share one recipe: an executable environment whose final state is checked by programmatic assertions, often with invariants that must hold (\eg, AutomationBench's guardrails). Such environments are either hand-built or mined from artifacts that carry checks, such as pull requests with tests. Physical tasks have neither: written guides carry no executable check. \system supplies this check by compiling guides into environments with goal predicates $G$, safety constraints $C$, and a certified expert.

\section{The \texorpdfstring{\raisebox{-0.22em}{\includegraphics[height=1.05em]{figures/logo/physhow_logo_header.png}}}{PhysHow} System}
\label{sec:method}

Turning written how-to guides into environments where robots can practice requires filling in the objects, contact mechanics, and outcome checks that texts leave unstated. \system casts environment creation as closed-loop synthesis in simulation (\Figref{fig:pipeline}). We first define what makes a generated environment physically valid (\Secref{sec:formulation}), then describe the harness that guides and verifies synthesis (\Secref{sec:harness}), and finally build the \dataset suite (\Secref{sec:dataset}).

\subsection{Environment Formulation}
\label{sec:formulation}

Verifying a physical task requires ground-truth simulator state, whereas a deployable robot policy must act from onboard sensors. Each MuJoCo~\citep{todorov2012mujoco} environment therefore separates two access modes over the same robot commands $a_t$. Under \emph{privileged access}, environment rules and a closed-loop \emph{expert policy} $\sigma$ read the ground-truth state $s_t$, including object poses, joint angles, contact forces, and liquid levels. Under \emph{restricted access}, an evaluated \emph{agentic} or \emph{\ac{vla} policy} $\pi$ receives only the task instruction, RGB camera views, and proprioception (using head, wrist, and third-person cameras on a mobile Franka manipulator unless noted otherwise).

\paragraph{Procedural scenes and transition rules.}
Written guides name objects and steps, yet omit how everyday layouts vary and how non-rigid effects unfold. From a guide, a \emph{synthesis agent} models articulated 3D objects $O$ in Blender and defines a scene sampler $\gS$ that varies object poses, joint states, and physical parameters across initial states $s_0 \sim \gS$ (\Figref{fig:pipeline}). For phenomena beyond rigid-body contact, such as liquid filling, cutting, latching, or breakage, the synthesis agent writes step-level transition rules $\Phi$ that read $s_t$ to apply forces or update physical variables (\eg, water rising while a tube stays beneath an open faucet).

\begin{figure*}[t]
  \centering
  \includegraphics[width=\linewidth]{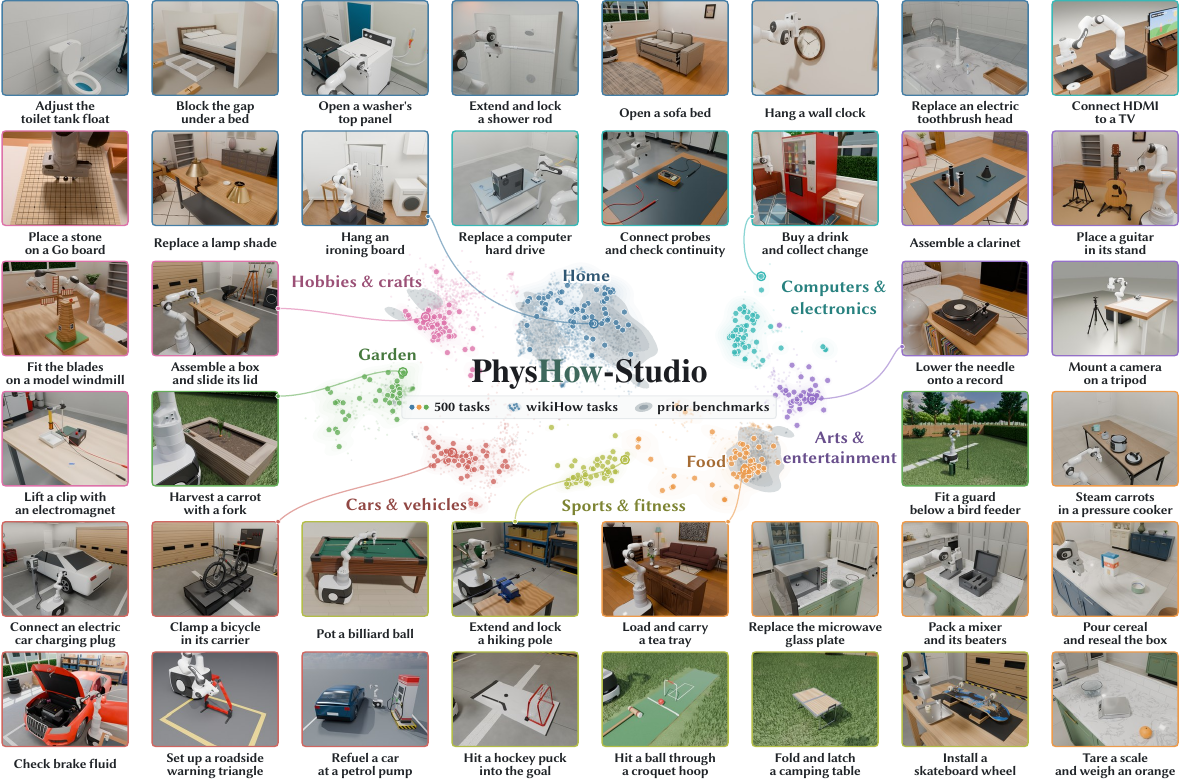}
  \caption{\textbf{Task and scene diversity in \dataset.} Center: task distribution across eight everyday domains compared with prior benchmarks, which cluster mainly around household and kitchen tasks. Surround: example environments spanning appliance operation, electronics, instrument adjustment, garden work, and vehicle maintenance.}
  \label{fig:scene_diversity}
\end{figure*}

\paragraph{Goal predicates and safety constraints.}
In physical procedures, earlier steps act as physical preconditions for later ones: unless stage clips are spread first, a microscope slide cannot sit flat (\Figref{fig:teaser}). Contact geometry and $\Phi$ therefore enforce intermediate steps naturally, leaving episode evaluation to check only the intended outcome and irreversible damage. Specifically, the synthesis agent defines \emph{goal predicates} $G(s_t)$ as a conjunction of target conditions (\eg, holder seated and slide flat in \Figref{fig:pipeline}) and \emph{safety constraints} $C(s_t)$ against failures such as cracking a slide or dropping glassware. Satisfied predicates in $G(s_T)$ measure subgoal progress, while full episode success for a trajectory $s_{0:T}$ under policy $\pi$ is
\begin{equation}
  J(s_0, \pi) \;=\; \Big[\, \bigwedge_{t=0}^{T} C(s_t) \Big] \;\wedge\; G(s_T).
  \label{eq:success}
\end{equation}

\paragraph{Physical fail-to-pass criterion.}
Unlike software benchmarks with existing test suites (\Secref{sec:related}), here the synthesis agent writes both the physical world ($O, \gS, \Phi$) and its checks ($G, C$). An unverified draft could therefore satisfy $G$ passively at start or specify a goal that cannot be completed physically. To check both conditions automatically, the synthesis agent also writes a closed-loop \emph{expert policy} $a_t = \sigma(s_t)$ acting in object-relative frames from $s_t$. An environment is valid if every sampled scene $s_0 \sim \gS$ starts in collision-free static equilibrium and satisfies
\begin{equation}
  J(s_0, \mathbf{0}) = 0 \quad \text{and} \quad J(s_0, \sigma) = 1,
  \label{eq:acceptance}
\end{equation}
where $\mathbf{0}$ holds the robot still. Requiring $J(s_0, \mathbf{0}) = 0$ rules out passive completion, while $J(s_0, \sigma) = 1$ certifies that the scene geometry, rules, and checks admit a working physical solution before restricted-access policies $\pi$ are evaluated under $J$.

\subsection{The \system Agentic Harness}
\label{sec:harness}

One-shot generation rarely satisfies \Secref{sec:formulation}: synthesis agents often overwrite joint values or attach objects without grasping, or produce scenes that stall due to tight clearances, unactivated rules, or misplaced goal regions. The \system harness turns synthesis into a closed-loop process built around three mechanisms.

\paragraph{Enforcing physical interaction.}
Given open simulator access, coding agents often fake progress by teleporting objects or setting joint angles directly in code. \system locks the MuJoCo solver, robot controller, and evaluator behind a read-only state interface, so the synthesis agent specifies only object models and scene sampling ($O, \gS$), transition rules ($\Phi$), checks ($G, C$), and the expert policy ($\sigma$). Every state change must therefore arise from physical contact and dynamics.

\paragraph{Debugging from simulation feedback.}
Unlike code bugs that raise error messages, physical failures happen silently when a latch jams, a grasp slips, or a target region is misaligned. Whenever \Eqref{eq:acceptance} fails, the harness returns grounded diagnostics from the rollout: \emph{motion and contact traces} locating joint saturation or lost contact, \emph{predicate readings} reporting failed conditions with their measured physical values, and \emph{failure-frame views} rendered at initialization or stall. These signals tell the synthesis agent whether to revise the environment or the expert policy $\sigma$. In \Figref{fig:pipeline} (\emph{mounting a microscope slide}), for instance, the zero-action check flags that the slide already registers as \texttt{loaded} at $t = 0$ because the stage-seat target region sits too high, prompting the agent to lower it; when a slide cracks or a latch jams, contact readings and failure views likewise show whether to adjust part clearances, transition thresholds, or $\sigma$.

\paragraph{Verifying solvability across scenes.}
Passing on a single nominal layout still leaves two common failure modes: perturbed objects can spawn in collision or fall out of reach, and an expert policy $\sigma$ with hardcoded coordinates fails once poses shift. After the nominal scene passes, the harness tests five scenes sampled independently from $\gS$, checking initial static equilibrium and \Eqref{eq:acceptance} on every draw and returning diagnostics from any failing scene for revision. Accepting an environment only when all five scenes pass ensures that both scene geometry and $\sigma$ generalize across layout variations.

\subsection{Scaling to \dataset}
\label{sec:dataset}

Applying \system to instructional articles from wikiHow~\citep{koupaee2018wikihow} yields \dataset, a suite of 500 manipulation environments across eight everyday domains (\Figref{fig:scene_diversity}). From a source corpus of 8{,}104 step-by-step articles, we screen for physical tasks, extract manipulation procedures, and select tasks across domains. Whereas prior benchmarks focus largely on household and kitchen tasks~\citep{li2022behavior1k,nasiriany2026robocasa365}, Home and Food account for 69 and 66 tasks in \dataset, with the remaining 73\% spanning Computers and Electronics, Cars and Vehicles, Hobbies and Crafts, and Sports and Fitness (65 each), Arts and Entertainment (64), and Garden (41). Tasks range from assembling instruments and connecting electronics to maintaining vehicles and manipulating garden tools across indoor and outdoor settings, with physics-triggered transition rules $\Phi$ supporting operations such as filling, fastening, and activating mechanisms.

\dataset supports policy evaluation under restricted access across scenes sampled from $\gS$ (\Secref{sec:exp_bench}). 
Its programmatic checks also provide feedback for trial-and-error practice, through which policies can acquire operational precautions left unstated in written guides (\Secref{sec:exp_experience}). 
Rolling out the closed-loop expert \(\sigma\) on newly sampled scenes generates multi-view demonstrations for policy training without human teleoperation (\Secref{sec:exp_vla}).

\section{Experiments}
\label{sec:experiments}

We evaluate generated environment quality (\Secref{sec:exp_gen}), test where frontier agentic policies stall on \dataset (\Secref{sec:exp_bench}), and study how generated environments improve both agentic policies via practice (\Secref{sec:exp_experience}) and \ac{vla} policies via expert policy rollouts (\Secref{sec:exp_vla}), followed by real-robot transfer (\Secref{sec:exp_sim2real}).

\subsection{Environment Synthesis Quality}
\label{sec:exp_gen}

\paragraph{Setup.}
We evaluate \system against unverified coding harnesses and retrieval-based generation (\Tabref{tab:gen_comparison}). On $12$ written how-to guides, we compare \system (\inlinelogo{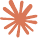}Claude Opus~5.5 [High]) with vanilla harnesses---Claude Code (\inlinelogo{claude}Claude Opus~5.5 [High]) and Codex (\inlinelogo{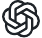}GPT-6.1~Sol [High])---prompted to build runnable Franka Panda environments without our verification harness (\Secref{sec:harness}). Because retrieval pipelines cannot ingest open-ended guides outside fixed repositories, we also evaluate GenSim2~\citep{hua2024gensim2} across all $22$ of its long-horizon tasks (PartNet-Mobility/YCB assets with kPAM planning), mounting the Franka arm on a stationary tabletop so \system (6.1-Sol [High]) matches GenSim2's embodiment while synthesizing all assets, predicates, and expert policies from text alone.

\vspace{-0.5em}
\paragraph{Metrics.}
We audit three axes: \textbf{Physics} (\emph{Pass}) checks nominal completion, initial stability, contact penetration, and physically driven motion; \textbf{Task validity} tests whether predicates reject verified invalid outcomes (\emph{Reject}) and whether expert policies solve perturbed starts (\emph{Solve}); \textbf{Visual fidelity} uses order-swapped \inlinelogo{gpt}GPT-6~Astra [High] judgments to score object (\emph{Asset}) and scene (\emph{Scene}) realism.

\begin{table}[t]
  \centering
  \caption{\textbf{Environment synthesis quality} (\%) on 12 how-to guides (top) and on the 22 GenSim2~\citep{hua2024gensim2} long-horizon tasks (bottom).}
  \label{tab:gen_comparison}
  \footnotesize
  \setlength{\tabcolsep}{1.5pt}
  \begin{tabular*}{\linewidth}{@{\extracolsep{\fill}}llccccc@{}}
    \toprule
    \multirow{2}{*}{Method} & \multirow{2}{*}{Backbone} & Physics & \multicolumn{2}{c}{Task validity} & \multicolumn{2}{c}{Visual fidelity} \\
    \cmidrule(lr){3-3}\cmidrule(lr){4-5}\cmidrule(l){6-7}
    & & Pass$\uparrow$ & Reject$\uparrow$ & Solve$\uparrow$ & Asset$\uparrow$ & Scene$\uparrow$ \\
    \midrule
    \multicolumn{7}{@{}l}{\emph{12 written how-to guides}} \\
    Claude Code & \modellogo{claude}Opus 5.5 & 58.3 & 75.0 & 30.0 & 22.9 & 29.2 \\
    Codex & \modellogo{gpt}6.1-Sol & 25.0 & 83.3 & 31.7 & 29.2 & 35.4 \\
    \system & \modellogo{claude}Opus 5.5 & \textbf{91.7} & \textbf{91.7} & \textbf{91.7} & \textbf{97.9} & \textbf{85.4} \\
    \midrule
    \multicolumn{7}{@{}l}{\emph{22 GenSim2 long-horizon tasks~\citep{hua2024gensim2}}} \\
    GenSim2 & kPAM & 0.0 & 0.0 & 42.7 & 4.5 & 34.1 \\
    \system & \modellogo{gpt}6.1-Sol & \textbf{90.9} & \textbf{100.0} & \textbf{91.8} & \textbf{95.5} & \textbf{65.9} \\
    \bottomrule
  \end{tabular*}
\end{table}

\begin{figure}[h]
  \centering
  \includegraphics[width=\columnwidth]{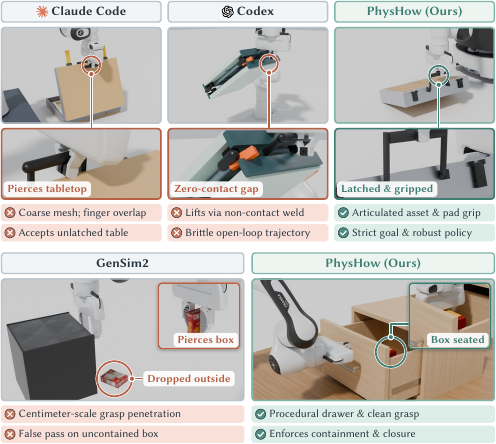}
  \caption{\textbf{Qualitative comparison of generated environments.} Folding and carrying a table (\emph{top}) and placing a box into a drawer (\emph{bottom}), compared with vanilla harnesses and GenSim2~\citep{hua2024gensim2}.}
  \label{fig:gen_qual}
\end{figure}

\begin{figure}[h]
  \centering
  \includegraphics[width=\columnwidth]{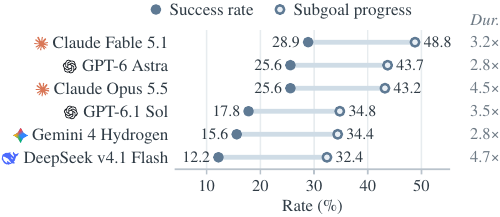}
  \caption{\textbf{Agentic policy evaluation on \dataset.} Full-task success rate, subgoal progress, and normalized duration across 30 environments (three scenes each).}
  \label{fig:bench_main}
  \vspace{-1em}
\end{figure}

\vspace{-0.5em}
\paragraph{Results.}
On the $12$ guides, adding closed-loop verification raises Opus~5.5 from $58.3\%$ to $91.7\%$ physics pass and triples multi-scene solvability from $30.0\%$ to $91.7\%$ (\Tabref{tab:gen_comparison}, \Figref{fig:gen_qual}). Without simulation feedback, vanilla harnesses optimize for nominal visual completion: they overwrite joint states or attach objects mid-air, and write open-loop scripts that break under pose shifts. On the $22$ GenSim2 tasks, \system (6.1-Sol) reaches $90.9\%$ physics pass and $100\%$ invalid-outcome rejection, whereas GenSim2 exposes common failures of unverified retrieval: retrieved assets spawn intersecting the table or floating, keypoint grasps penetrate rigid geometry, nearly a third of tasks fail across $20$ planner seeds, and lax predicates accept half-open articulations or uncontained objects. Combining procedural Blender modeling with multi-scene verification resolves both shortcut scripts and mismatched retrieved geometry.

\subsection{Evaluating Agentic Policies on \dataset}
\label{sec:exp_bench}

\paragraph{Setup.}
With verified environments in place, we evaluate six frontier multimodal models as \emph{agentic policies} across $30$ \dataset environments with three randomized scenes each ($90$ episodes per model): five proprietary models (\inlinelogo{claude}Claude Fable~5.1 [Med], \inlinelogo{gpt}GPT-6~Astra [Med], \inlinelogo{claude}Claude Opus~5.5 [Med], \inlinelogo{gpt}GPT-6.1~Sol [Med], and \inlinelogo{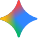}Gemini~4~Hydrogen [Med]) and one open-weight model (\inlinelogo{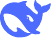}DeepSeek~v4.1~Flash [High]). Under restricted access, each policy observes RGB camera views, proprioception, and the language instruction, and calls robot control tools at each turn. To separate step-level planning from physical execution, we report full-task \emph{\ac{sr}}, \emph{subgoal progress} (Prog., fraction of terminal goal predicates met), and \emph{normalized duration} (Dur., median execution time relative to the expert policy $\sigma$ across successful episodes).

\begin{figure}[t]
  \centering
  \includegraphics[width=\linewidth]{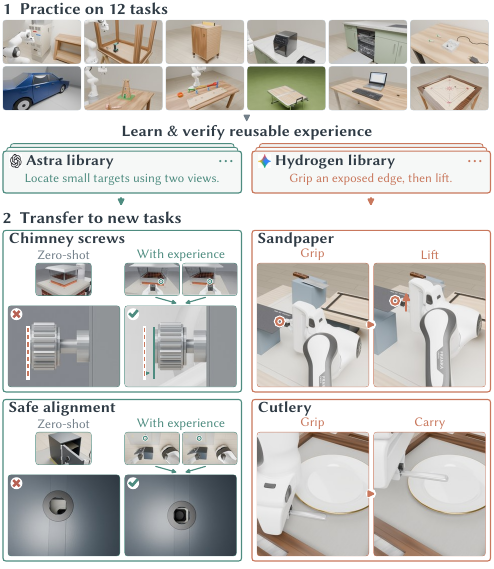}
  \caption{\textbf{Experience reuse on unseen tasks.} Practice yields reusable procedures: two-view localization for chimney screws and safe alignment, and exposed-edge grasping for sandpaper and cutlery. Safe alignment shows local progress; the grasping pairs show successive actions with experience.}
  \label{fig:practice_qual}
  \vspace{-1em}
\end{figure}

\vspace{-0.5em}
\paragraph{Results.}
Across all six models, subgoal progress ($32.4\%$--$48.8\%$) substantially exceeds full-task success ($12.2\%$--$28.9\%$, \Figref{fig:bench_main}), and successful runs still take $2.8$--$4.7\times$ the duration of $\sigma$. Breaking success down by task property shows why (\Tabref{tab:bench_breakdown}): agentic policies plan step order reliably and handle coarse placement (open-weight v4.1-Flash reaches $58.3\%$ on placement), yet stall on precise alignment, constrained assembly ($0.0\%$--$11.1\%$), and chains of three or more goal predicates. Because written guides omit low-level physical precautions, small errors such as an unverified grasp or incomplete seating block all downstream steps.

\subsection{Transfer of Action Experience}
\label{sec:exp_experience}

\begin{figure*}[t]
  \centering
  \includegraphics[width=\linewidth]{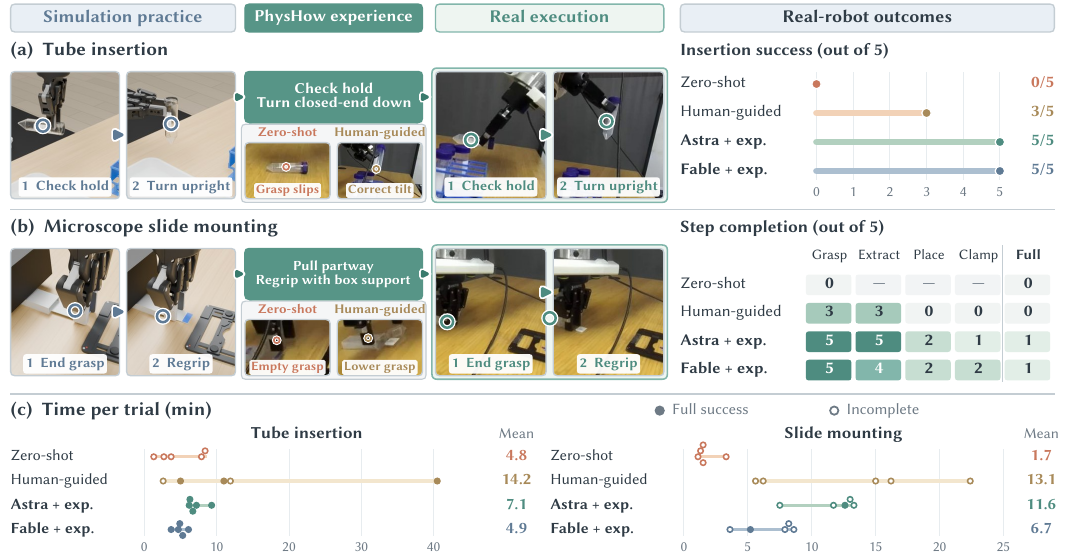}
  \vspace{-1em}
  \caption{\textbf{Simulation-derived experience for real-world manipulation.}(a,b) Matched simulation and real-world rollouts for orienting a held tube and regripping a box-supported slide. Green cards highlight \system experience queried by Astra; insets show zero-shot failures and human-guided corrections. Right: tube insertion success and slide step completion across five trials per condition (dashes denote unreached steps). (c) Trial durations and means; filled and hollow markers denote complete and incomplete trials, respectively.}
  \label{fig:sim2real}
  \vspace{-1em}
\end{figure*}

\paragraph{Setup.}
Because agentic policies stall mainly on unstated physical details (\Secref{sec:exp_bench}), we test whether practicing in \system environments yields operational habits that transfer to new tasks. Two models, 6-Astra [High] and 4-Hydrogen [Med], each practice independently on $12$ diverse environments. Following ASPIRE~\citep{lu2026aspire}, each model attempts tasks as an agentic policy, reviews its failed trajectories and visual observations to propose operational tips, and retains tips verified on new scenes of the practice tasks in its own frozen experience library. We then evaluate each model on $12$ unseen tasks with and without its library.

\paragraph{Results.}
Adding learned experience raises unseen-task success from $33.3\%$ to $41.7\%$ for 6-Astra and doubles it from $16.7\%$ to $33.3\%$ for 4-Hydrogen, alongside clear gains in subgoal progress (\Tabref{tab:experience_selected12}). These gains transfer across distinct objects because practice captures reusable perceptual and contact habits (\Figref{fig:practice_qual}): 6-Astra applies two-view localization to align chimney screws and safe anchors, while 4-Hydrogen uses exposed-edge grasping to lift sandpaper and handle cutlery.

\begin{table}[t]
  \centering
  \caption{\textbf{Success rate ($\uparrow$, \%) by task property.} Parentheses indicate the number of tasks in each group. Each task is evaluated on three scenes.}
  \label{tab:bench_breakdown}
  \footnotesize
  \setlength{\tabcolsep}{0pt}
  \begin{tabular*}{\linewidth}{@{\extracolsep{\fill}}lcccccc@{}}
    \toprule
    Property & \collogo{claude}Fable & \collogo{gpt}Astra & \collogo{claude}Opus & \collogo{gpt}Sol & \collogo{gemini}Hydro. & \collogo{deepseek}Flash \\
    \midrule
    \multicolumn{7}{@{}l}{\emph{Interaction type}} \\
    Placement (4) & 83.3 & 50.0 & 58.3 & 58.3 & 33.3 & 58.3 \\
    Adjustment (11) & 36.4 & 36.4 & 39.4 & 18.2 & 21.2 & 12.1 \\
    Assembly (15) & 8.9 & 11.1 & 6.7 & 6.7 & 6.7 & 0.0 \\
    \midrule
    \multicolumn{7}{@{}l}{\emph{Number of goal predicates}} \\
    1--2 (10) & 53.3 & 46.7 & 40.0 & 26.7 & 26.7 & 16.7 \\
    3--4 (12) & 11.1 & 13.9 & 16.7 & 5.6 & 2.8 & 8.3 \\
    $\geq$5 (8) & 25.0 & 16.7 & 20.8 & 25.0 & 20.8 & 12.5 \\
    \bottomrule
  \end{tabular*}
\end{table}

\begin{table}[t]
  \centering
  \caption{\textbf{Experience transfer on 12 new tasks.} SR is success rate and Prog. is the fraction of goal conditions satisfied at episode end.}
  \label{tab:experience_selected12}
  \small
  \setlength{\tabcolsep}{3pt}
  \begin{tabular*}{\linewidth}{@{\extracolsep{\fill}}lcccc@{}}
    \toprule
    & \multicolumn{2}{c}{SR (\%, $\uparrow$)} & \multicolumn{2}{c}{Prog. (\%, $\uparrow$)} \\
    \cmidrule(lr){2-3}\cmidrule(l){4-5}
    Model & Zero-shot & With exp. & Zero-shot & With exp. \\
    \midrule
    \modellogo{gpt}6-Astra & 33.3 & \textbf{41.7} & 48.1 & \textbf{61.9} \\
    \modellogo{gemini}4-Hydrogen & 16.7 & \textbf{33.3} & 29.7 & \textbf{59.0} \\
    \bottomrule
  \end{tabular*}
\end{table}

\subsection{Training VLA Policies with Expert Demonstrations}
\label{sec:exp_vla}

\paragraph{Setup.}
Text experience helps agentic policies that reason over tool calls, whereas end-to-end \ac{vla} policies require dense action trajectories. Because every accepted \system environment pairs a scene sampler $\gS$ with an expert policy $\sigma$, rolling out $\sigma$ supplies diverse multi-view demonstrations without human teleoperation. We collect $2{,}000$ trajectories ($500$ per task) across four multi-stage household environments under randomized object poses, physical parameters, lighting, and surface textures, and fine-tune a single multi-task $\pi_{0.5}$ checkpoint~\citep{black2025pi05}, evaluated closed-loop at $15\text{ Hz}$ under restricted access.

\vspace{-0.5em}
\paragraph{Results.}
Pretrained $\pi_{0.5}$-DROID~\citep{black2025pi05,khazatsky2024droid} scores $0.0\%$ zero-shot on both the $30$-task evaluation split and these four tasks, failing to chain multi-step articulated contacts. Across $200$ unseen scenes ($50$ per task),  fine-tuning on automatically generated $\sigma$ rollouts lifts the single $\pi_{0.5}$ policy to $14.5\%$ mean success, reaching $32.0\%$ on slotting two slices and latching the toaster lever, $16.0\%$ on placing a loaf and closing the breadbox lid, and $10.0\%$ on pulling, holding, and releasing cordless blinds across novel poses and textures. Rolling out $\sigma$ thus turns privileged state-based solutions into image-based control for \ac{vla} post-training.

\subsection{Sim-to-Real Transfer}
\label{sec:exp_sim2real}

Finally, we test whether experience from \system practice transfers to a real Franka Panda on two procedures: tube insertion and microscope slide mounting (\Figref{fig:sim2real}). Across five trials per condition, we compare zero-shot 6-Astra, 6-Astra guided live by an operator, and both 6-Astra and Fable~5.2 equipped with the experience library distilled by 6-Astra in \system. Live guidance helps only partially: guided 6-Astra inserts the tube in three of five trials and never places the slide correctly. Much like a written guide, verbal corrections such as ``not vertical enough'' or ``lower the fingers'' remain procedural and sparse, and some physical limits are hard to put into words: when the wrist twisted toward its joint limits, the operator had to stop the robot and recover it by hand.

With the \system library and no human input, both agentic policies insert the tube in all five trials, 2.0$\times$ (6-Astra) and 2.9$\times$ (Fable~5.2) faster than under guidance, and grasp the slide in every trial, whereas zero-shot 6-Astra never succeeds at grasping. The library phrases experience as checks the policy can measure and act on: confirming that the tube moves with the gripper before turning it, detecting an empty grasp from the finger opening to retry lower, and regripping the slide's middle while the box still supports it. It also encodes recovery, enabling 6-Astra to resolve the same wrist twist on its own and to back out and reinsert when the tube jams. Practice in \system thus translates procedural knowledge into low-level action: guides and operators specify what to do, while practice supplies how to do it.

\section{Conclusion}
\label{sec:conclusion}

\system uses coding agents to turn written how-to guides into executable robot environments whose solvability is certified by a closed-loop expert policy. Its automated validity and solvability checks produced 500 environments of \dataset and their demonstrations without human inspection, and evaluating on \dataset exposes a clear gap between step-level planning and multi-step physical execution for current agentic and \ac{vla} policies. Experience from simulation transfers to unseen tasks and to multi-stage real-robot execution, and demonstrations train a multi-task $\pi_{0.5}$ \ac{vla} policy without human teleoperation.

\paragraph{Acknowledgments.}
The authors thank Zimo Wen for help with the real robot setup and Prof. Jonathan T. C. Liu, Chenlong Wang, and Shanshan Zhong for helpful discussions.

{\small
\bibliographystyle{ieeenat_fullname}
\bibliography{reference_header,references}
}

\clearpage
\appendix
\renewcommand{\dblfloatpagefraction}{0.8}
\renewcommand{\thefigure}{A\arabic{figure}}
\renewcommand{\thetable}{A\arabic{table}}
\renewcommand{\thealgorithm}{A\arabic{algorithm}}
\setcounter{figure}{0}
\setcounter{table}{0}
\makeatletter
\setlength{\@fptop}{0pt}
\makeatother
\section{Environment and Harness Details}
\label{app:system}

\subsection{Environment Components and Robot Interface}

\begin{figure}[b]
  \centering
  \includegraphics[width=\columnwidth]{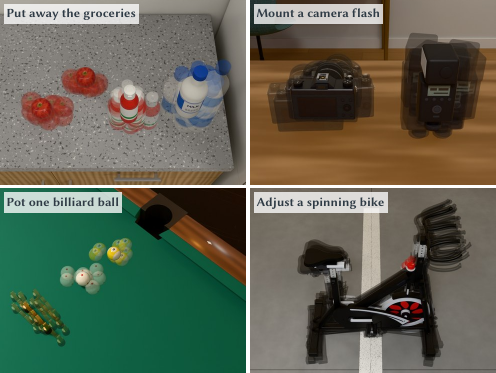}
  \caption{\textbf{Environments as initial-scene distributions.} Object poses and joint values change between draws $s_0 \sim \gS$, so each environment defines a distribution over initial scenes rather than one layout. A policy solves the task only if it reacts to what it observes, and replaying one fixed trajectory fails.}
  \label{fig:app_scene_dist}
\end{figure}

\system turns a written how-to guide into a self-contained MuJoCo~\citep{todorov2012mujoco} simulation environment where a robot executes the procedure and its outcome is checked (Section~3.1, Section~3.2; Figure~2). Written guides omit object geometry, layout variation, non-rigid effects, and completion criteria, and everyday procedures span mechanisms that a fixed asset or predicate library cannot anticipate. A coding agent therefore models task-specific articulated objects $O$ in Blender for each guide and writes a scene sampler $\gS$ that varies object poses, initial joint values, and internal quantities across draws $s_0 \sim \gS$. \Figref{fig:app_scene_dist} shows that $\gS$ defines a distribution over initial scenes rather than one layout, so a policy solves the task only by reacting to what it observes, and replaying one fixed trajectory fails. The simulator state $s_t$ exposes physical readings such as body poses, joint states, contact forces, and internal variables, and each environment writes read-only predicates on its own objects to define the goal $G$ and irreversible-damage constraints $C$ for the episode outcome $J(s_0, \cdot)$ (Equation~1).

Unrestricted environment code can fake progress by teleporting parts or setting joint angles (Section~3.2). Transition rules $\Phi$ run at each physics substep and read $s_t$ to apply forces to bodies or joints or update internal variables such as water volume or cut length, so the robot must cause every state change through contact. Every policy acting in the environment uses one command interface on the mobile Franka manipulator: moving along a path, opening or closing the two-finger gripper, and waiting.

\subsection{Validity Checks and Synthesis Loop}

The synthesis agent authors both the simulated world and its outcome predicates, so an unchecked draft can start unstable, satisfy its own goal passively, or specify an unreachable goal (Equation~2). A generated environment is useful only if it can be solved, so the synthesis agent also writes a closed-loop expert policy $\sigma$ that reads privileged simulator state $s_t$ and must complete the task on every sampled scene through the shared command interface. Algorithm~\ref{alg:synthesis} tests five sampled scenes $s_0 \sim \gS$ in every revision round under three checks and returns predicate readings, contact traces, and failure views whenever any scene fails.

\begin{algorithm}[t]
  \caption{\system closed-loop synthesis}
  \label{alg:synthesis}
  \begin{algorithmic}[1]
    \State Draft $O, \gS, \Phi, G, C, \sigma$ from the written guide
    \Repeat
      \State Sample five initial scenes from $\gS$
      \State Run the scene, zero-action, and expert checks on every scene
      \State \textbf{if} all five scenes pass \textbf{then} \Return verified environment
      \State Revise $O, \gS, \Phi, G, C$, or $\sigma$ from rollout diagnostics
    \Until{time budget is exhausted}
  \end{algorithmic}
\end{algorithm}

\paragraph{Scene check.} The scene check verifies at $t = 0$ that no bodies interpenetrate, stationary objects connect to the ground through contact, and the scene stays at rest. It catches objects that spawn in collision, float in midair, or slide at reset.

\paragraph{Zero-action check.} The zero-action check holds the robot still until all motion and internal variables settle and verifies $J(s_0, \mathbf{0}) = 0$. It catches goals met without manipulation, such as a misplaced target region that counts an untouched part as seated.

\paragraph{Expert check.} The expert check runs $\sigma$ under the shared episode monitor, which fails on any $C$ violation and records $J(s_0, \sigma) = 1$ once $G$ holds over a sustained window. It catches unreachable goals, jammed mechanisms, and expert policies brittle to pose shifts. \Figref{fig:app_rollouts} shows $\sigma$ executing long, multi-stage procedures across diverse mechanisms and rooms under this command interface, where the robot produces every intermediate milestone from the initial state to completion through contact.

\section{Constructing \dataset}
\label{app:dataset}

\dataset is curated with \system from the $117{,}980$ articles in a public snapshot of English wikiHow~\citep{koupaee2018wikihow} (Section~3.3). We first remove question-and-answer pages and tip lists, which contain no procedure. An LLM then reads each article's title, category, and step headlines and determines whether the procedure is completed by handling physical objects. A guide on choosing a laptop, for example, has steps but involves no manipulation and is excluded. Ambiguous articles are retained at this point, since later stages filter false positives whereas an excluded article cannot be recovered. This screen leaves $8{,}104$ guides.

Each environment requires the robot to act through rigid contact and turns downstream effects, such as water flowing or a part splitting open, into transition rules $\Phi$. Full-text review therefore asks whether a single-arm robot with a two-finger gripper can execute the guide at furniture scale. A guide on tying a bowline involves real objects, but its progress depends on how flexible rope deforms, and it is excluded. Remaining guides are stripped to their hand-action steps and checked for whether one hand can finish a standalone workflow in a single room; a procedure that holds a panel with one hand while driving a screw with the other is rejected. The final selection draws $500$ recognizable tasks of moderate length balanced across the eight domains in Figure~3 and keeps one representative per manipulation pattern.

\begin{figure*}[p]
  \centering
  \includegraphics[width=\linewidth]{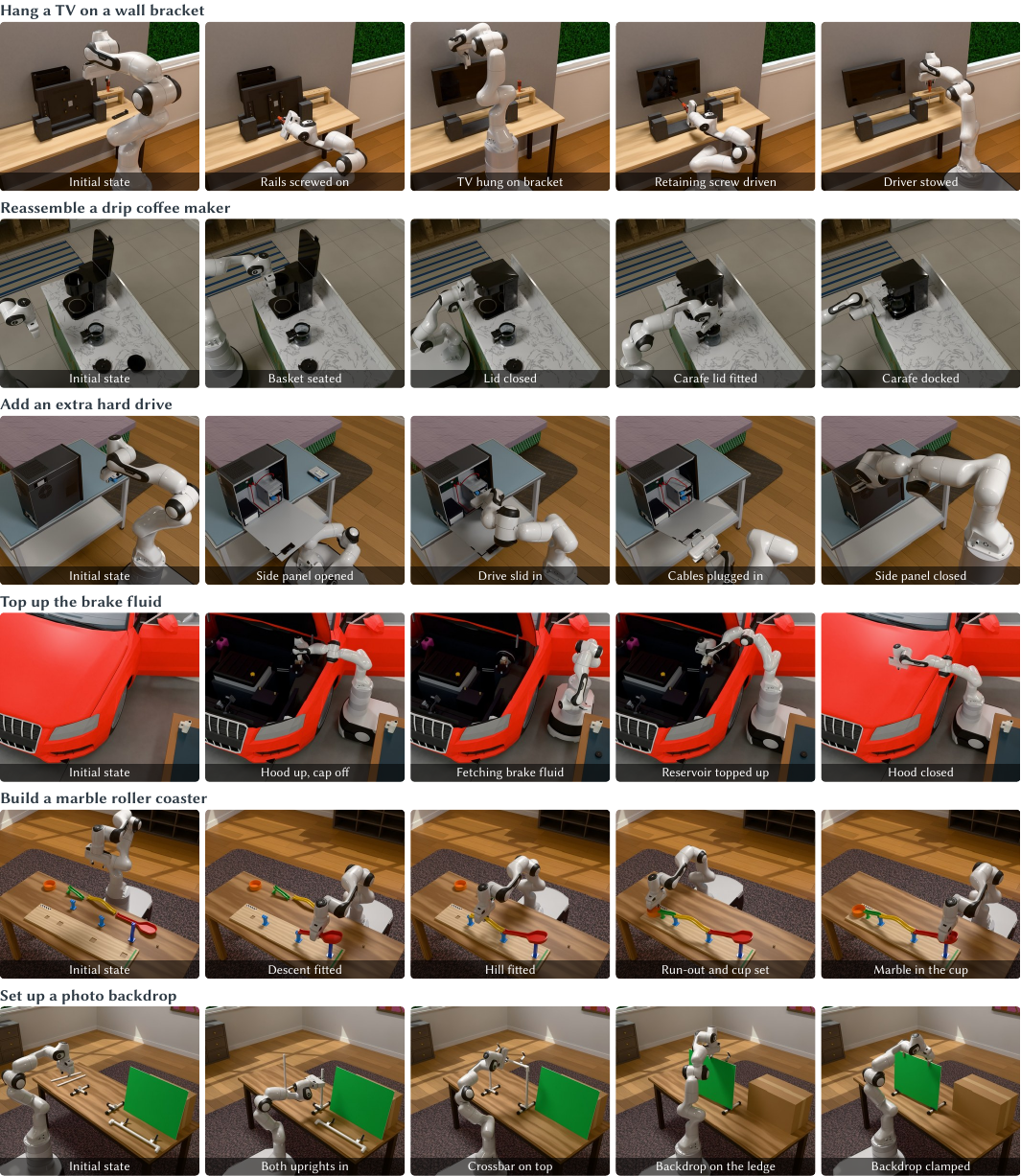}
  \caption{\textbf{Closed-loop expert rollouts in \dataset.} Certified environments span long, multi-stage procedures over diverse mechanisms and rooms, and the robot produces every intermediate state through contact under the shared command interface. Each row runs from the initial state through intermediate milestones to completion.}
  \label{fig:app_rollouts}
\end{figure*}

\begin{figure*}[p]
  \ContinuedFloat
  \centering
  \includegraphics[width=\linewidth]{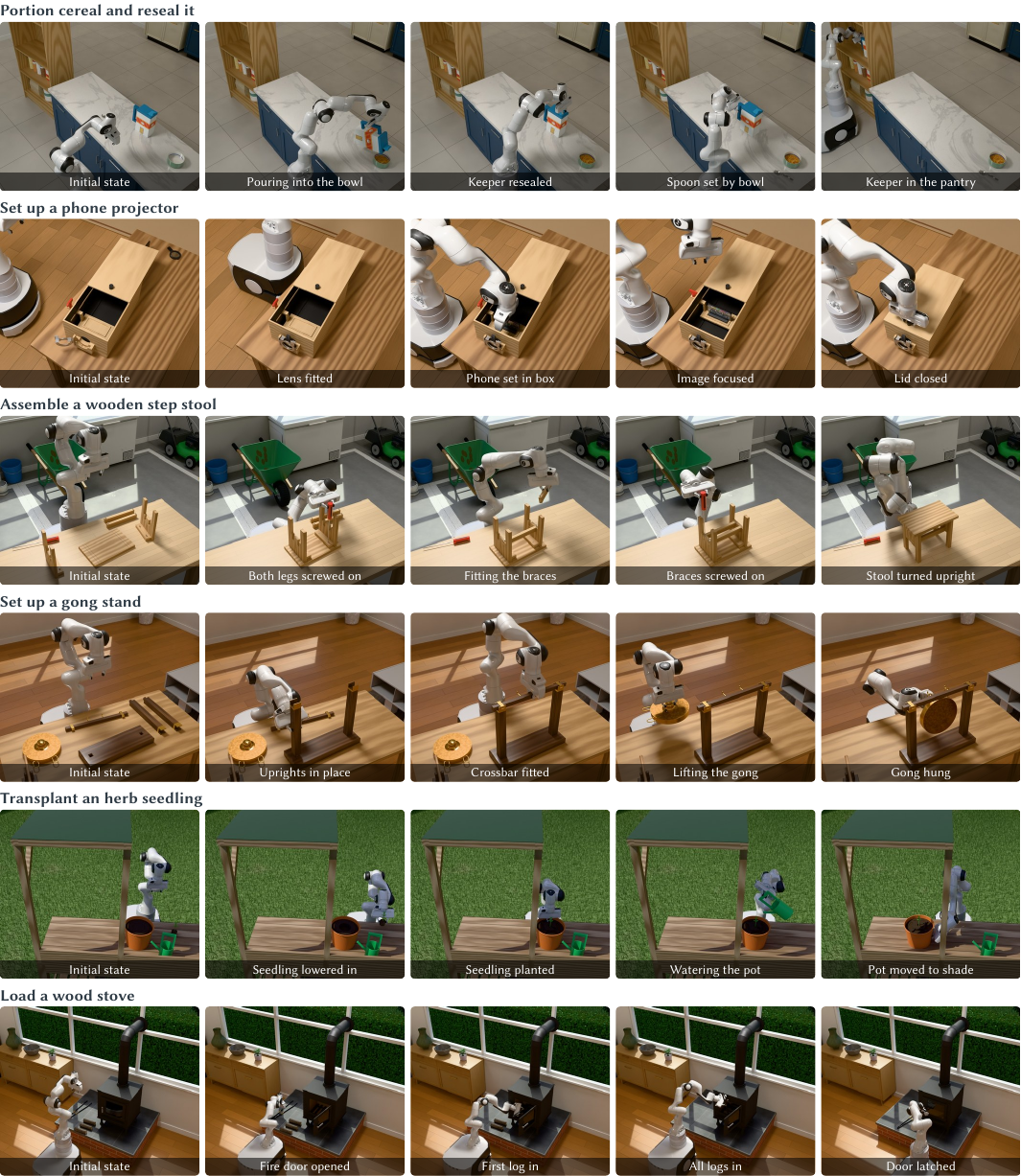}
  \caption{(continued)}
\end{figure*}

\section{Environment Synthesis Evaluation}
\label{app:gen_eval}

The synthesis experiments in Section~4.1 (Table~1) test whether closed-loop physical verification improves generated environments over general-purpose coding agents and asset-retrieval pipelines.

\subsection{Guide Synthesis Setup}

We compare \system (\inlinelogo{claude}Claude Opus~5.5 [High], where brackets denote reasoning effort) on $12$ \dataset guides (Table~1, \emph{top}) against two vanilla harnesses, namely general-purpose coding agents run in their official command-line harnesses without \system's interface or checks: Claude Code (Opus~5.5 [High]) and Codex (\inlinelogo{gpt}GPT-6.1~Sol [High]). Claude Code shares \system's model and reasoning effort, so that pair isolates the harness. All three methods receive the same task text (title, description, steps, and goal), container image with MuJoCo and Blender, and $240$-minute limit per task. The vanilla agents are prompted to build a runnable Franka Panda simulation of the task. They write their own demonstration and may simulate, render, and revise within the budget. \system runs Algorithm~\ref{alg:synthesis} and stops when all checks pass, and an external auditor evaluates all three methods from each environment's simulator model, state, and success predicate.

\begin{figure}[t]
  \centering
  \includegraphics[width=\columnwidth]{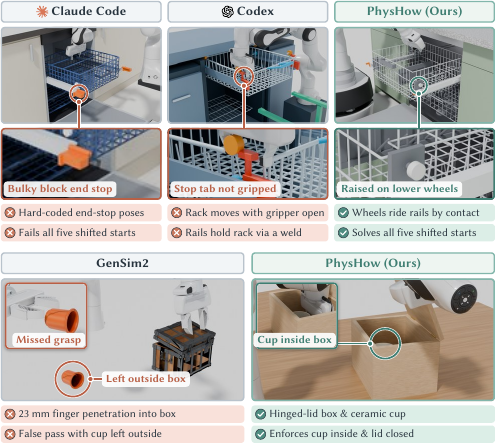}
  \caption{\textbf{Effect of validity checks on generated environments.} Vanilla harnesses and retrieval-based generation run without validity checks, so they yield environments that look plausible but have non-functional mechanisms or brittle demonstrations. \system's environments stay functional across sampled scenes.}
  \label{fig:app_gen_qual}
\end{figure}

\subsection{Evaluation Metrics}

An environment's own check cannot certify quality because the same agent writes both the scene and the predicate.

\paragraph{Physics (\emph{Pass}).} Unverified scripts can reach goal poses by overwriting simulator states, dragging ungrasped objects, penetrating meshes, or spawning objects mid-air or inside the table. An environment passes when its nominal demonstration completes the task through forward physics stepping alone and fails to move the object when replayed with the gripper open. The rollout must also avoid rigid penetration, and objects must stay at rest when the robot remains still at reset.

\paragraph{Invalid-outcome rejection (\emph{Reject}).} A lax predicate can report success even when the procedure is incomplete or done backwards. We construct one invalid outcome per task, confirm its invalidity from simulator state outside the environment, and require the built-in predicate to return failure. A furnace-filter environment, for example, must reject a closed panel whose filter was inserted backwards with its airflow outward.

\paragraph{Multi-scene solvability (\emph{Solve}).} Open-loop scripts can pass in one nominal layout yet break under small pose shifts. We test each demonstration across five starts created by small rigid shifts of the non-robot scene. All methods share this perturbation because vanilla environments rarely define $\gS$.

\paragraph{Visual fidelity (\emph{Asset} and \emph{Scene}).} Crude primitives or implausible layouts can pass physical and predicate checks yet look nothing like the real task. \inlinelogo{gpt}GPT-6~Astra [High] compares each pair in both orders from the task text and $24$ matched-viewpoint frames per demonstration. The winner scores $1$ point, and a tie or an order disagreement gives each side $0.5$. The judge cites frames to answer two questions:

\begin{promptbox}{Judge questions}
\textbf{Asset realism.} Which version's task objects, tools and their visible functional parts look more like real examples?\\
\textbf{Task-scene realism.} Which version shows the more plausible everyday setup for this specific task?
\end{promptbox}

Claude Code hard-codes the end-stop poses for raising a dishwasher's upper rack (\Figref{fig:app_gen_qual}, \emph{top}), so its demonstration fails all five shifted starts. Codex welds the rack to its rails, and the rack still moves when the rollout is replayed with the gripper open. \system models a wheeled rack that rides the rails by contact across all five starts.

\subsection{GenSim2 Comparison}

Retrieval pipelines cannot handle open-ended guides outside fixed asset libraries, so we evaluate the retrieval-based generator GenSim2~\citep{hua2024gensim2} on all $22$ of its long-horizon tasks (Table~1, \emph{bottom}). GenSim2 runs in SAPIEN with its PartNet-Mobility and YCB assets and kPAM planner, and takes the first successful seed out of $20$ per task. \system (6.1-Sol [High]) mounts a stationary tabletop Franka arm to match GenSim2's embodiment and synthesizes assets, $\gS$, predicates, and $\sigma$ from text stripped of asset IDs. Both methods undergo the audit above, where \emph{Reject} leaves a joint halfway open, a faucet open, or an object at its tabletop start.

GenSim2's retrieved assets often spawn intersecting the table or floating before dropping, and its keypoint grasps drive rigid fingers through object walls. Its predicates also accept half-open drawers and uncontained objects, so several nominal demonstrations report success even when the object remains outside its container (Figure~4, \emph{bottom}). GenSim2 misses the grasp when storing a cup in a box (\Figref{fig:app_gen_qual}, \emph{bottom}), pushes its fingers into the box, and leaves the cup outside, yet its predicate still reports success. \system builds a hinged-lid box whose goal predicate requires the cup inside with the lid closed, and its expert completes the task across sampled scenes.

\section{Agentic Policy Evaluation Protocol}
\label{app:policy_eval}

The benchmark in Section~4.2 tests how well multimodal models execute \dataset procedures as agentic policies $\pi$ that observe onboard sensors and call robot control tools. Each policy sees two cameras and its own sensors and acts through high-level tools for planned collision-free travel, force-limited straight-line motion, gripper commands, waiting, re-observing, and giving up; every call returns the robot state and head and wrist images. The policy cannot read simulator state, drive the robot from code, or declare success (prompt box below). Episodes allow at most $150$ tool calls and $600$\,s of simulated time, and simulation pauses during model inference.

\begin{promptbox}{Policy instructions (excerpt)}
You are controlling a simulated mobile manipulator through tools. You only see what its head and wrist cameras see and read what its own sensors report; nothing else about the scene is available. [\dots] The environment decides success by itself and ends the episode on its own once the task is done and has stayed done for a moment. [\dots] Call exactly one robot tool at a time and look at its result before deciding the next command. [\dots] Code has no network and cannot drive the robot: only the tool calls above do.
\end{promptbox}

Six models run in their official command-line agent harnesses (Figure~5): \inlinelogo{claude}Claude Fable~5.1 [Med], \inlinelogo{gpt}GPT-6~Astra [Med], \inlinelogo{claude}Claude Opus~5.5 [Med], \inlinelogo{gpt}GPT-6.1~Sol [Med], \inlinelogo{gemini}Gemini~4~Hydrogen [Med], and \inlinelogo{deepseek}DeepSeek~v4.1~Flash [High]. Stratified sampling over domain and task length selects $30$ \dataset environments ($3$ scenes $s_0 \sim \gS$ each) across three interaction types (Table~2): \emph{Placement} at target locations, \emph{Adjustment} of mechanisms (\eg, knobs or switches), and \emph{Assembly} by inserting, tightening, or replacing parts. Full-task \ac{sr} requires all goal predicates in $G$ to hold at termination with no safety violation in $C$. Subgoal progress (\emph{Prog.}) is the terminal fraction of $G$ met, and normalized duration (\emph{Dur.}) is the median execution-time ratio relative to $\sigma$ on the same scene over successful episodes.

\section{Practice and Experience Transfer}
\label{app:practice}

The experiments in Section~4.3 test whether trial-and-error \emph{practice} in \system environments lets an agentic policy distill operational habits from failed rollouts into a text \emph{experience library} that transfers to unseen tasks. Our procedure adapts ASPIRE~\citep{lu2026aspire} (Algorithm~\ref{alg:practice}) and keeps a candidate entry only if it helps a fresh policy pass an entry-specific local check on newly sampled scenes $s_0 \sim \gS$, so the library holds habits that generalize rather than fixes for one layout.

\begin{algorithm}[t]
  \caption{Practice and experience transfer}
  \label{alg:practice}
  \begin{algorithmic}[1]
    \State Start with an empty experience library
    \For{each practice task}
      \State Worker attempts the task and reviews its failures
      \State Worker proposes entries, each with a local check
      \State Verifier (a fresh policy) runs the task on new scenes with the library plus one proposed entry
      \State Entries whose local check holds join the library
    \EndFor
    \State Evaluate each test task without the library (zero-shot) and with the library in the system prompt
  \end{algorithmic}
\end{algorithm}

A \emph{worker} attempts each practice task, reviews its failure logs and images, and proposes entries with local checks. A \emph{verifier} tests one proposed entry at a time alongside the current library on new scenes, and a \emph{coordinator} schedules practice and formats accepted entries with a \emph{Trigger} and a \emph{Procedure} and, where applicable, a \emph{Check} and \emph{Limits}, without scene-specific coordinates.

\begin{figure}[t]
  \centering
  \includegraphics[width=\columnwidth]{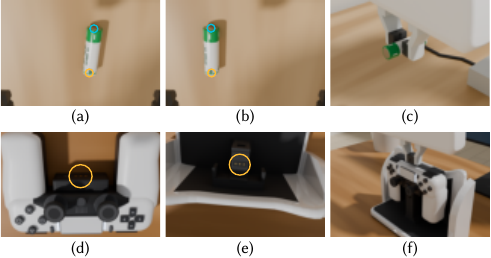}
  \caption{\textbf{Visual localization across tasks.} An entry learned on battery pickup (a--c) resolves contact depth by matching features across two wrist views and transfers to controller docking (d--f). It applies to a different object and task because it encodes a perception habit rather than a task-specific motion.}
  \label{fig:experience_transfer}
\end{figure}

\inlinelogo{gpt}GPT-6~Astra [High] and \inlinelogo{gemini}Gemini~4~Hydrogen [Med] each practice on $12$ environments and are evaluated on $12$ random benchmark tasks that share no procedures or objects with the practice set (Table~3). Test runs place the frozen library in the system prompt, and zero-shot runs omit it. One verified 6-Astra entry appears below; it drives screw and safe alignment (Figure~6) and transfers from battery pickup to failed-placement recovery during controller docking (\Figref{fig:experience_transfer}).

\begin{promptbox}{Resolve contact depth through matched wrist views}
\textbf{Trigger.} A stationary part has identifiable features but uncertain contact depth; measurement can precede grasping.

\textbf{Procedure.} With an empty gripper, choose clear overhead viewing space from the head image. Inspect achieved pose and finger/camera clearance. Acquire wrist images before and after lateral translation along the jaw direction, retaining orientation and returned poses. Match the same features precisely: an end-face center must not become a rim point. For a cylinder, distinguish its axis midpoint from its top surface, offset by the measured radius; do not substitute an assumed support height. Rematch or acquire clearer views if ambiguous.

\textbf{Check.} Reconstructed features reproject onto their corresponding visible features in both images, with positive depths and plausible geometry.
\end{promptbox}

Contact habits transfer across objects in the same manner: 4-Hydrogen learns an exposed-edge grasping entry during practice on furnace-filter replacement and reuses it at test time to pick up sandpaper for knife sharpening and to lift flat cutlery (Figure~6). Its procedure pushes a thin sheet past the table edge with a closed gripper until the overhang exceeds finger depth, grasps horizontally at the midpoint of the exposed edge, and checks that the measured gripper width matches the sheet thickness.

\section{VLA Training Details}
\label{app:vla}

The experiments in Section~4.4 test whether demonstrations from the certified expert $\sigma$ can train an end-to-end \ac{vla} policy without human teleoperation. The expert $\sigma$ acts at $15\text{ Hz}$ in the robot's command space, so each rollout step logs external and wrist RGB images in the DROID camera layout~\citep{khazatsky2024droid}, robot joint angles, and gripper state together with the executed $7$-D joint-position target and $1$-D gripper command, giving $938\text{K}$ frames across the $2{,}000$ trajectories. All four environments come from arm-only procedures in \dataset and mount the robot on a fixed tabletop pedestal to match pretrained $\pi_{0.5}$-DROID~\citep{black2025pi05,khazatsky2024droid}. The tasks require slotting two bread slices into a toaster and latching its lever; placing a loaf into a breadbox and closing its lid; locking a portafilter into a coffee machine and setting a cup beneath its spout; and pulling down, holding, and returning cordless blinds. Every episode samples $s_0 \sim \gS$, where $\gS$ translates objects and support surfaces, rotates them about the vertical axis, and shifts the cordless blinds laterally. Movable parts vary in mass, friction, and joint damping, and scenes randomize lighting intensity alongside countertop and wall textures.

Training initializes a single multi-task model from the pretrained $\pi_{0.5}$-DROID \ac{vla} backbone, distinguishes the four tasks by language instructions, and fine-tunes all parameters for $10{,}000$ steps with batch size $128$ on two NVIDIA H200 GPUs. Closed-loop evaluation compares pretrained $\pi_{0.5}$-DROID and one fine-tuned policy under $J(s_0,\cdot)$ on $50$ unseen initial states $s_0 \sim \gS$ per task within a $720$-step ($48\text{ s}$) budget. Each query predicts a $15$-step action chunk and executes $8$ steps before re-observing.

\section{Real-Robot Experiment Details}
\label{app:real}

\subsection{Shared Interface and Hardware}

The real-robot experiments in Section~4.5 (Figure~7) test whether an experience library distilled in simulation transfers to physical execution and how it compares with live human guidance. Transfer works because the simulated practice environment exposes the same tools, with the same names and meaning, as the real robot (\Tabref{tab:app_tools_real}), and its cameras sit at the calibrated real poses. The real setup uses a Franka Panda arm, Robotiq 2F-85 gripper, and wrist ZED Mini and external ZED 2i cameras. Each model runs in its official command-line client and drives the arm through a tool server that supplies the instructions below alongside the task prompt.

\begin{table}[t]
  \centering
  \caption{\textbf{Shared tools for simulated practice and the real robot.} Motion calls block until the arm stops and return the measured fingertip pose.}
  \label{tab:app_tools_real}
  \footnotesize
  \setlength{\tabcolsep}{3pt}
  \begin{tabularx}{\columnwidth}{@{}l>{\raggedright\arraybackslash}p{0.26\columnwidth}>{\raggedright\arraybackslash}X@{}}
    \toprule
    Tool & Arguments & Effect \\
    \midrule
    \texttt{observe} & cameras & Return state and ruler-marked camera images \\
    \texttt{get\_robot\_state} & \textemdash & Return robot state without images \\
    \texttt{move\_to} & target position, yaw, tilt & Move fingertips straight to an absolute pose \\
    \texttt{move\_relative} & position and yaw offsets & Step from current pose, keeping tilt \\
    \texttt{open\_gripper} & \textemdash & Open the gripper fully \\
    \texttt{close\_gripper} & grip force & Close and report whether an object is held \\
    \texttt{set\_gripper\_width} & width, grip force & Set finger spacing and report hold \\
    \texttt{pixel\_to\_point} & camera, pixel coordinates & Project an image pixel to a 3D base point \\
    \texttt{go\_home} & \textemdash & Return to the home pose above the table \\
    \texttt{wait} & duration & Hold still for the requested time \\
    \texttt{finish} & success flag, summary & End the episode and report the result \\
    \bottomrule
  \end{tabularx}
\end{table}

\begin{promptbox}{Real-robot instructions}
Tools for a real robot arm with a two-finger gripper and cameras. Coordinates are metres in the robot base frame (+x forward, +y left, +z up); positions are for the TCP between the fingertips and the gripper points down unless move\_to tilts it. Call observe first, use pixel\_to\_point to locate what you see (pixels refer to the last observed image of that camera), approach from above, ask for one motion at a time and observe again after acting. Requests outside the limits are refused with the reason; a move that stops on contact means the gripper touches something: move up, never push through.

\medskip
\noindent\textbf{Task (tube insertion).} On the table there is a test tube and a test-tube rack. Task: pick up the test tube with the gripper and put it into any empty slot of the rack, then let go of it. When it is in the rack (or you cannot do it), call finish and describe the result.
\end{promptbox}

The conditions in Section~4.5 differ in what is appended after the task text: zero-shot appends nothing, human-guided appends the operator's transcribed words for the current step, and the library conditions append the experience library under a heading that marks it as advice rather than a script.

\begin{figure*}[t]
  \centering
  \includegraphics[width=\linewidth]{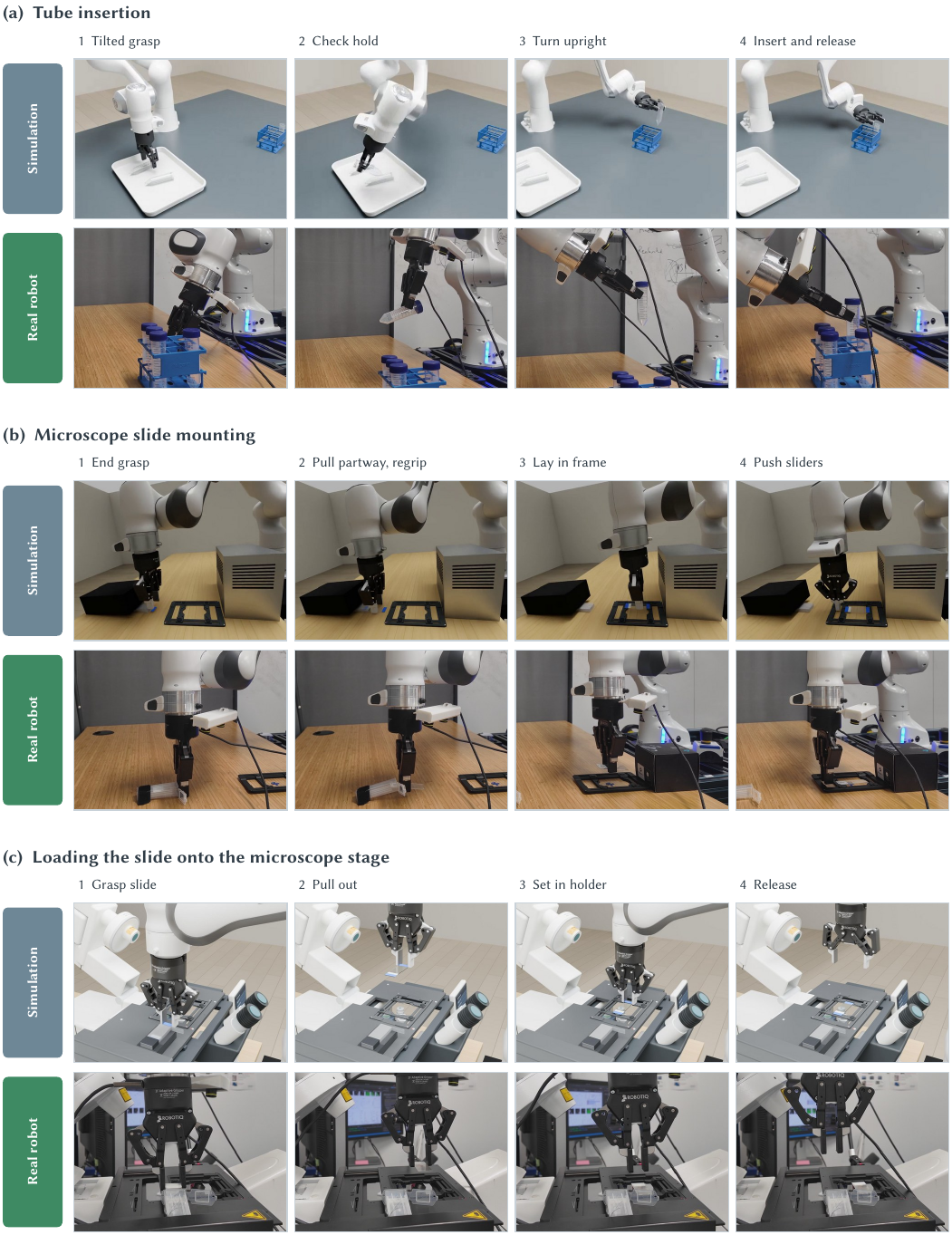}
  \caption{\textbf{Matched simulation and real-robot rollouts.} The practice scenes reproduce the real objects and go through the same steps as the real robot: (a) tube insertion in MuJoCo and (b) microscope slide mounting in Isaac Sim.}
  \label{fig:app_sim2real}
\end{figure*}

\subsection{Practice Environments and Experience Library}

Experience entries depend on real object geometry and failure modes, such as finger opening and slide fracture under excessive force. MuJoCo models the 50\,mL centrifuge tube, nine-slot rack, and tray, and Isaac Sim models the slide box, two-slider frame, and breakable slide (\Figref{fig:app_sim2real}). Practice in \system runs \inlinelogo{gpt}GPT-6~Astra across sampled scenes of both tasks. The entry below drives the check that the tube moves with the gripper before turning (Section~4.5, Figure~7a).

\begin{promptbox}{Verify a tube hold before turning}
\textbf{Trigger.} The fingers have closed across the body of a sideways tube that must be lifted and turned upright.

\textbf{Procedure.} Check for both an object-held report and a nonzero finger opening. Lift clear of the tray, then observe that the intended tube is out of the tray, moved with the gripper and remains held. Check the held report and finger opening again after turning or transfer, together with the visible tube attitude, before attempting insertion.
\end{promptbox}

A second entry drives the midpoint regrip of a box-supported slide (Section~4.5, Figure~7b).

\begin{promptbox}{Withdraw a plate partway, regrip its middle, then pull it out and lift}
\textbf{Trigger.} A thin plate is held at its protruding end and the rest of it is still inside a close-fitting holder lying on the table.

\textbf{Procedure.} Pull along the plate's measured long side, away from the holder's mouth, keeping the grasp height and orientation, in short moves. After each move read the achieved travel, the error and the finger opening, and compare the holder with fixed landmarks in the fixed camera: the plate advances with a steady opening while the holder stays in place. With about half of the plate exposed and its far end still supported inside the holder, open the gripper, rise, and move the fingers back along the plate to its middle. Descend to the same grasp height and close: the plate's own width with a held report is the hold. Pull the rest of the plate out at that height. Lift once the far end is visibly out of the mouth.
\end{promptbox}

\subsection{Conditions and Evaluation}

The four conditions in Section~4.5 test whether live verbal guidance replaces practiced checks and whether 6-Astra's library transfers to \inlinelogo{claude}Claude Fable~5.2. We run 6-Astra zero-shot and under live operator guidance (including manual arm recovery at wrist joint limits), and run both 6-Astra and Fable~5.2 with 6-Astra's library. Each condition runs five trials from varied hand-placed poses. Tube insertion succeeds once the tube is released upright in the rack. Slide mounting requires all four steps in Figure~7: grasping, withdrawing, placing flat in the frame, and clamping with the sliders. Trial duration spans start to termination and includes guidance time.

\begin{table*}[t]
  \centering
  \caption{\textbf{Positioning of \system.} \emph{Scaling axis}: the quantity that increases with additional generation. \emph{Physics mechanisms}: the physical phenomena covered by the tasks. \emph{Solvability}: None, no check; Filtered, kept when a solver rollout or success-rate threshold succeeds; Reference, a human demonstration or solution; Certified, a closed-loop expert succeeds on every sampled scene.%
  }
  \label{tab:related_comparison}
  \footnotesize
  \setlength{\tabcolsep}{4pt}
  \newcommand{\no}{\textemdash}
  \begin{tabular*}{\textwidth}{@{\extracolsep{\fill}}lrllll@{}}
    \toprule
    Method & \# Tasks & Task distribution & Scaling axis & Physics mechanisms & Solvability \\
    \midrule
    Articraft~\citep{zhou2026articraft} & \no & Articulated objects & Assets & Articulated & N/A \\
    Artisan~\citep{cai2026artisan} & \no & Articulated objects & Assets & Articulated & N/A \\
    Text2Sim~\citep{xiong2026text2sim} & \no & Physics-based animation & Simulations & Rigid, deformable, cloth & N/A \\
    \midrule
    RoboGen~\citep{wang2024robogen} & 155 & LLM-proposed manipulation tasks & Tasks & Rigid, articulated, soft-body & None \\
    GenSim2~\citep{hua2024gensim2} & 100 & Tabletop articulated manipulation & Tasks and demonstrations & Rigid, articulated & Filtered \\
    AnyTask~\citep{gong2025anytask} & 301 & Primitive tabletop manipulation & Tasks and demonstrations & Rigid, articulated & Filtered \\
    FATE~\citep{wei2026fate} & 352 & Asset-library household tasks & Tasks & Rigid, articulated & Filtered \\
    RoboPlayground~\citep{wang2026roboplayground} & 10+12 & Block manipulation & Tasks & Rigid & None \\
    \midrule
    MimicGen~\citep{mandlekar2023mimicgen} & 18 & Predefined manipulation tasks & Demonstrations & Rigid, articulated & Reference \\
    RoboTwin 2.0~\citep{chen2026robotwin2} & 50 & Predefined bimanual tabletop tasks & Demonstrations & Rigid, articulated & Filtered \\
    EmbodiedSWE~\citep{shen2026embodiedswe} & 28 & Predefined dexterous tasks & Demonstrations & Deformable, fluid, cutting & Reference \\
    SimFoundry~\citep{ranawaka2026simfoundry} & 7 & Video-reconstructed scenes & Scenes and demonstrations & Rigid, articulated & None \\
    \midrule
    \textbf{\system} & \textbf{500} & \textbf{Everyday human procedures} & \textbf{Tasks and demonstrations} & \textbf{Open-ended (fluid, cutting, fastening)} & \textbf{Certified} \\
    \bottomrule
  \end{tabular*}
\end{table*}

\section{Comparison with Prior Benchmarks and Generators}
\label{sec:appendix_related}

Prior simulation suites and generators (Section~2) typically trade off open-ended task diversity against verified task solvability. \Tabref{tab:related_comparison} compares \system with representative embodied benchmarks, asset/simulation generators, task generators, and robot data-scaling pipelines along task distribution, scaling axis, physical mechanisms, and solvability guarantees.

\end{document}